\documentclass[pdflatex,sn-vancouver-num]{sn-jnl}

\usepackage{graphicx}%
\usepackage{multirow}%
\usepackage{amsmath,amssymb,amsfonts}%
\usepackage{amsthm}%
\usepackage{mathrsfs}%
\usepackage[title]{appendix}%
\usepackage{xcolor}%
\usepackage{textcomp}%
\usepackage{manyfoot}%
\usepackage{booktabs}%
\usepackage{pgfplots}%
\pgfplotsset{compat=1.18}%
\usetikzlibrary{arrows.meta,positioning,fit,calc,shapes.geometric}%
\usepackage{algorithm}%
\usepackage{algorithmicx}%
\usepackage{algpseudocode}%
\usepackage{listings}%
\usepackage{float}

\theoremstyle{thmstyleone}%
\theoremstyle{thmstyletwo}%

\theoremstyle{thmstylethree}%

\begin{document}

\title[Segmentation and Inpainting for lymphoma PET monitoring]{DDPM Inpainting and Segmentation Filtering for $^{18}$F-FDG PET/CT Imaging}


\author*[1]{\fnm{Arnaud} \sur{Bougaham}}\email{arnaud.bougaham@umons.ac.be}

\author[2]{\fnm{Maxence} \sur{Bomo}}\email{maxence.bomo@grenoble-inp.org}

\author[3]{\fnm{Tom} \sur{Paunet}}\email{t-paunet@chu-montpellier.fr}

\author[3]{\fnm{Denis} \sur{Mariano-Goulart}}\email{d-mariano\_goulart@chu-montpellier.fr}

\author[3]{\fnm{Florentin} \sur{Kucharczak}}\email{kucharczak@lirmm.fr}

\affil*[1]{\orgdiv{Department of Computer Science, Software and Artificial Intelligence}, \orgname{University of Mons}, \orgaddress{\street{Rue de Houdain 9}, \city{Mons}, \country{Belgium}}}

\affil[2]{\orgdiv{ENSIMAG}, \orgname{Grenoble INP}, \orgaddress{\street{681 rue de la Passerelle}, \city{Saint-Martin-d'Hères}, \country{France}}}

\affil[3]{\orgdiv{LIRMM}, \orgname{University of Montpellier}, \orgaddress{\street{161 rue Ada}, \city{Montpellier}, \country{France}}}


\abstract{\textbf{Objective:} Evaluate a dual-output PET/CT pipeline for hypermetabolic lesion detection: a refined lesion mask plus a synthetic normal-reconstructed image, for practitioner-in-the-loop review.

\textbf{Methods:} On an AutoPET IV challenge subset (144 patients diagnosed with lymphoma), we trained a U-Net to segment gold-standard lesions and a diffusion model to reconstruct them with its normal estimated version. At inference, a first pass segmentation (pass1) flags suspicious regions, a diffusion model inpaints them with a normal reconstruction, and a second pass (pass2) highlights differences of this reconstruction compared to pass1. Shared patch features (SSIM/PSNR/RMSE and the soft masks) then follow two independent rules: slice screening (flag a slice) and lesion cleaning (voxel mask refinement). On the test set, we report: (i)~slice screening before/after filtering, (ii)~lesion Dice on GT$>$0 for pass1 vs pass1 cleaned, (iii)~a recall-matched pass1 baseline.

\textbf{Results:} Slice-screening F1 rises from 0.547 to 0.571 and false-positive slices are reduced by 16.7\% relative to unfiltered pass1, with recall falling from 0.908 to 0.870. For lesion capture, relative to the same permissive pass1, Dice falls from 0.930 to 0.899 while FP voxels drop by 62\% and recall from 0.868 to 0.817. At matched recall, a single-threshold pass1 baseline reaches Dice 0.895 with fewer FP than the cleaned pipeline. 

\textbf{Conclusions:} The pipeline is a dual-output generator (filtered mask + normal reconstructed). It reduces FP compared to a very sensitive segmentation, but does not outperform a carefully chosen pass1 threshold at matched recall.}




\maketitle

\section{Introduction}
\label{sec:introduction} 

The quantitative analysis of positron emission tomography combined with computed tomography (PET/CT) has become a cornerstone in the management of hematological malignancies, particularly for diffuse large B-cell lymphoma (DLBCL). As one of the most frequent subtypes of non-Hodgkin lymphomas, DLBCL accounts for 30–40\% of adult lymphoma cases worldwide. The global incidence of lymphoma continues to rise, partly due to the aging population and improved diagnostic practices~\cite{Bai2024_BMC}. Among imaging modalities, [\textsuperscript{18}F]fluorodeoxyglucose (FDG) PET/CT plays a central role in staging, therapeutic response assessment, and prognostic evaluation~\cite{BlancDurand2021_EJNMMI,Boellaard2024_JNM}. 

In this clinical context, the total metabolic tumor volume (TMTV) derived from FDG PET/CT is a powerful prognostic biomarker, with strong correlations to progression-free and overall survival in DLBCL patients~\cite{Jiang2022_EurRadiol,Boellaard2024_JNM}. Nevertheless, obtaining accurate and reproducible TMTV estimates remains a tedious and time-consuming process, requiring expert-driven manual or semi-automatic lesion delineation~\cite{Constantino2023_JDigitImaging}. Despite recent efforts toward standardization~\cite{Boellaard2024_JNM}, inter-observer variability and lack of reproducibility still limit large-scale or multicenter use of TMTV as a robust clinical endpoint.

In recent years, deep learning has emerged as a transformative paradigm for medical image segmentation, particularly in PET/CT oncology. Fully convolutional networks (FCNs), especially U-Net variants, have demonstrated remarkable capabilities in automatic lymphoma lesion segmentation and TMTV estimation, achieving Dice coefficients exceeding 0.7 on large datasets~\cite{BlancDurand2021_EJNMMI,Huang2025_MedPhys,Jiang2022_EurRadiol}. However, classical CNN-based approaches often struggle with false positives from physiological FDG uptake, inconsistent boundaries, or under-segmentation in low-contrast lesions~\cite{Constantino2023_JDigitImaging,Zhou2021_AJNMMI}. Recent architectural refinements have sought to address these limitations, such as multi-scale encoder-decoder feature fusion with cross-attention~\cite{Huang2025_MedPhys}, graph convolutional refinements~\cite{Xue2023_PhysMedBiol}, or segmentation priors based on anatomical consistency~\cite{Shi2023_JBHI,Tarai2025_Heliyon}. 

Beyond accuracy, new challenges in clinical integration are driving the field toward hybrid or interactive frameworks. The AutoPET challenge series~\cite{AUTOPET}, culminating in AutoPET IV, highlights the emerging need for \emph{human-in-the-loop} segmentation, where experts collaborate with AI systems to refine delineations in a clinically meaningful manner. This paradigm shift recognizes that AI should not merely automate, but augment expert interpretation by providing contextual understanding and interpretable reconstruction.

A key limitation of most existing approaches is their lack of contextual modeling. Traditional segmentation networks classify each voxel as lesion or background without reasoning about the underlying expected normal anatomy or metabolism. In contrast, reconstructing what healthy tissue should look like in suspicious regions could provide useful priors for identifying abnormal regions. This principle aligns with recent progress in unsupervised anomaly detection and generative modeling for PET/CT~\cite{Zotova2025_CMPB,Lei2019_PhysMedBiol,Ghafari2022_PhysMedBiol}. 

Denoising diffusion probabilistic models (DDPMs)~\cite{ho2020denoising} and related inpainting approaches have shown strong ability to synthesize plausible content in masked regions~\cite{lugmayr2022repaint}, making them attractive for producing lesion-free reconstruction alongside segmentation masks.

In this context, we propose a normal-reconstructed and filtered segmentation PET/CT framework for lymphoma-induced lesions. A 2.5D U-Net produces a first-pass lesion map (pass1). Suspected regions are inpainted with a DDPM trained on normal slices only, yielding a synthetic normal-reconstructed image. The same U-Net is reapplied on that reconstruction (pass2) to provide soft scores for filtering. Patch features are then extracted and feed two decision rules, i.e. keep or drop a pass1-positive slice and refine a pass1-positive voxel mask, evaluated separately. The dual clinical outputs are the cleaned pass1 mask and the normal-reconstructed image.

While related work already tackles false positives via anatomical priors, interactive correction, or anomaly-oriented reconstruction~\cite{Shi2023_JBHI,Constantino2023_JDigitImaging,Zotova2025_CMPB}, fewer studies jointly deliver a cleaned mask and a synthetic normal image for review. The primary objective is not to improve the state-of-the-art lesion Dice, but to bring a dual-output tool for practitioner-in-the-loop review. We therefore ask: (i)~at the slice level, does screening reduce false-alarm slices? (ii)~at the voxel level, does cleaning pass1 improve lesion overlap (Dice on GT$>$0) while cutting FP voxels on all slices, relative to a recall-matched single threshold?

The remainder of this paper is organized as follows. Section~\ref{sec:method} describes the cohort, training, inference pipeline, and the evaluation protocol. Section~\ref{sec:results} reports the slice screening, the pass1 vs pass1-cleaned lesion capture (including a recall-matched pass1 baseline), and qualitative examples. Section~\ref{sec:discussion} discusses the results and the limitations. Finally, Section~\ref{sec:conclusions} summarizes the main findings.

\section{Materials and Methods}
\label{sec:method}

\subsection{Database}

\subsubsection{Patients selection} 
The public FDG collection of AutoPET IV~\cite{AUTOPET} contains 1014 whole-body PET/CT studies from 900 patients. Positive cases come from 501 studies with histologically confirmed melanoma, lymphoma, or lung cancer, and 513 additional studies are negative cases. These images are hosted by The Cancer Imaging Archive (https://doi.org/10.7937/gkr0-xv29). For this work, we retained PET staging acquisitions for lymphoma-related lesions. It represents 144 patients. Only pathological FDG PET scans were used in this study.

From each whole-body FDG PET/CT examination, we extracted two-dimensional axial 400$\times$400 PET slices. Therefore, all subsequent analysis is slice-wise in 2D. Each slice was classified as normal (no lesion voxels) or abnormal (at least one annotated lesion voxel) and stored with voxel-wise ground-truth segmentation masks.

After preprocessing, 123 patients were randomly assigned to the training set and 21 patients to a held-out evaluation pool. The training set was used to train the segmentation U-Net and the DDPM inpainting model (normal slices only for DDPM). From the held-out pool, eight patients formed a validation set used solely to select and freeze the pipeline hyperparameters (signal-filter ranking metric and score threshold, lesion-cleaning gates, recall floor for refinement), and thirteen patients formed a frozen test set never used for any tuning.

Models are trained on a traditional patient-level train/validation split of the 123-patient training cohort. Pipeline hyperparameters are chosen on the 8 held-out validation patients, and the model is finally evaluated on the 13 test patients. We use a standard U-Net as a reproducible first-pass segmenter rather than comparing alternative architectures: the contribution is the dual-output inpaint-and-filter pipeline, assessed against a recall-matched threshold of the same pass1.

\subsubsection{PET parameters}
Patients fasted at least 6 h prior to the injection of approximately 350 MBq 18F-FDG. Whole-body PET/CT images were acquired using a Biograph mCT PET/CT scanner (Siemens, Healthcare GmbH, Erlangen, Germany) and were initiated approximately 60 min after intravenous tracer administration. PET Images were reconstructed iteratively (three iterations, 21 subsets) with Gaussian post-reconstruction smoothing (2 mm full width at half-maximum). Slice thickness on contrast-enhanced CT was 2 or 3 mm.

\subsection{Model description}
\label{subsection:Modeldescription}

We address lesion detection as a coupled detection-and-reconstruction problem on PET slices. At training time, the U-Net segmentation and DDPM inpainter are trained separately. At inference they form a single pipeline that generates: (1)~a filtered pass1 lesion mask and (2)~a synthetic normal-reconstructed image.

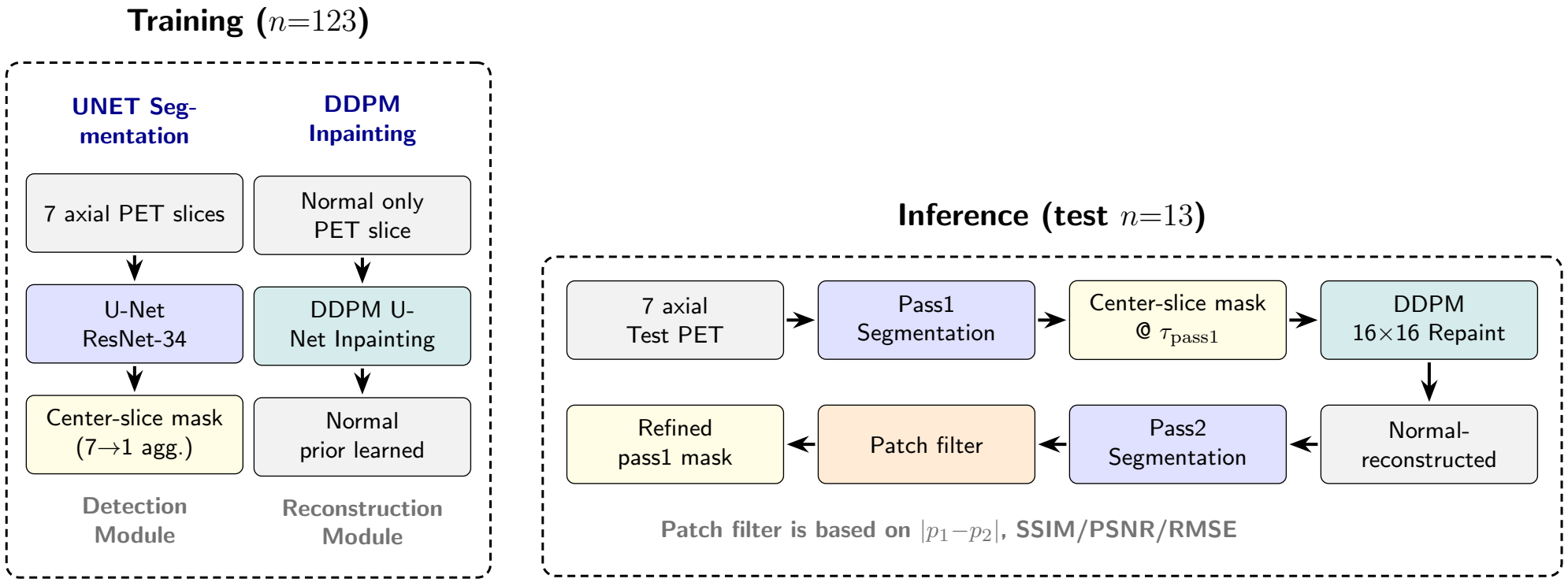
\begin{figure}[!h]
\centering
\resizebox{\textwidth}{!}{%
\begin{tikzpicture}[
  font=\sffamily,
  >=Stealth,
  node distance=0.42cm and 0.48cm,
  every node/.style={align=center},
  tbox/.style={draw, rounded corners=3pt, inner sep=5pt, minimum height=1.05cm,
               text width=2.55cm, font=\small\sffamily},
  ibox/.style={draw, rounded corners=3pt, inner sep=5pt, minimum height=1.05cm,
               text width=2.55cm, font=\small\sffamily},
  pet/.style={tbox, fill=black!5},
  mask/.style={tbox, fill=yellow!12},
  net/.style={tbox, fill=blue!12},
  ddpm/.style={tbox, fill=teal!16},
  ipet/.style={ibox, fill=black!5},
  inet/.style={ibox, fill=blue!12},
  iddpm/.style={ibox, fill=teal!16},
  igate/.style={ibox, fill=orange!16},
  iout/.style={ibox, fill=green!14},
  paneltitle/.style={font=\large\sffamily\bfseries},
  coltitle/.style={font=\small\sffamily\bfseries, text width=2.55cm},
  foot/.style={font=\small\sffamily\bfseries, text=black!55, text width=2.55cm},
  arr/.style={->, very thick, shorten >=1pt, shorten <=1pt},
]
\begin{scope}[local bounding box=TrainBB]
  \node[coltitle, blue!55!black] (At) at (0,0) {UNET Segmentation};
  \node[pet, below=0.28cm of At] (A1) {7 axial PET slices};
  \node[net, below=of A1] (A2) {U-Net\\ResNet-34};
  \node[mask, below=of A2] (A3) {Center-slice mask\\(7$\rightarrow$1 agg.)};
  \node[foot, below=0.18cm of A3] (A4) {Detection\\Module};
  \draw[arr] (A1) -- (A2);
  \draw[arr] (A2) -- (A3);

  \node[coltitle, blue!55!black] (Bt) at (3.05,0) {DDPM Inpainting};
  \node[pet, below=0.28cm of Bt] (B1) {Normal only PET slice};
  \node[ddpm, below=of B1] (B2) {DDPM U-Net Inpainting};
  \node[pet, below=of B2] (B3) {Normal prior learned};
  \node[foot, below=0.18cm of B3] (B4) {Reconstruction Module};
  \draw[arr] (B1) -- (B2);
  \draw[arr] (B2) -- (B3);
\end{scope}
\node[draw, densely dashed, rounded corners=5pt, line width=0.9pt, inner sep=9pt,
      fit=(At)(A4)(Bt)(B4)] (Tframe) {};
\node[paneltitle, above=0.18cm of Tframe] {Training ($n{=}123$)};

\node[ipet, right=1cm of Tframe.east, anchor=west] (I1) {7 axial\\Test PET};
\node[inet, right=0.45cm of I1] (I2) {Pass1\\Segmentation};
\node[mask, right=0.45cm of I2] (I3) {Center-slice mask\\@ $\tau_{\mathrm{pass1}}$};
\node[iddpm, right=0.45cm of I3] (I4) {DDPM\\16$\times$16 Repaint};
\draw[arr] (I1) -- (I2);
\draw[arr] (I2) -- (I3);
\draw[arr] (I3) -- (I4);

\node[pet, below=0.6cm of I4] (I5) {Normal-reconstructed };
\node[inet, left=0.45cm of I5] (I6) {Pass2\\Segmentation};
\node[igate, left=0.45cm of I6] (I7) {Patch filter};
\node[mask, left=0.45cm of I7] (I8) {Refined\\pass1 mask};
\draw[arr] (I4) -- (I5);
\draw[arr] (I5) -- (I6);
\draw[arr] (I6) -- (I7);
\draw[arr] (I7) -- (I8);

\node[foot, text width=10.0cm, below=0.35cm of I8.south west, anchor=north west] (I9)
  {Patch filter is based on $|p_1{-}p_2|$, SSIM/PSNR/RMSE};

\node[draw, densely dashed, rounded corners=5pt, line width=0.9pt, inner sep=9pt,
      fit=(I1)(I4)(I5)(I8)(I9)] (Iframe) {};
\node[paneltitle, above=0.18cm of Iframe] {Inference (test $n{=}13$)};
\end{tikzpicture}%
}
\caption{Overview: training (left) and inference (right). The dual outputs are the refined (cleaned) pass1 mask and the synthetic normal-reconstructed image}
\label{archi}
\end{figure}

The framework comprises three main components: a 2.5D U-Net segmenter (ResNet-34 encoder pre-trained on ImageNet), a 2D DDPM-based inpainting module trained on normal slices and used at inference to synthesize healthy PET content in suspicious (masked) regions, and a patch-level refinement that uses pass2 (segmentation on the repainted regions) soft probabilities together with original-vs-inpainted appearance scores (RMSE, PSNR, SSIM). Pass1 (segmentation of the original slice) and pass2 share the same U-Net weights. For segmentation, each sample stacks seven contiguous axial slices (3 before + 1 center + 3 after) as input channels, so the network can use a neighboring context when predicting the center mask. The training supervises the seven predictions, while inference uses the single centered mask obtained by weighted aggregation of those seven channels. The DDPM, as for it, operates on a single PET slice only (MONAI diffusion U-Net with a DDPM scheduler and repaint-style inference on a $16\times16$ grid). Figure~\ref{archi} summarizes training and inference.

\subsubsection{Training}
\label{subsubsection:Training}

\noindent\textbf{U-Net Segmentation:} The U-Net segmentation is trained for up to 500 epochs with the Adam optimizer (learning rate $1\times10^{-4}$, weight decay $3\times10^{-4}$, $\beta_1{=}0.5$, $\beta_2{=}0.999$), following common settings for medical U-Net training. We use deterministic training with fixed random seeds for reproducibility. To prevent overfitting and improve generalization, we employ dropout with rate 0.3 applied before the final activation layers. Input data are center-cropped from 400$\times$400 to 311$\times$311 (maximal crop that keeps all the pathological signal) and resized to $128\times128$. Training uses a traditional patient-level train/validation split of the 123-patient cohort. We retain the highest validation Dice checkpoint rather than the final epoch. The same patient lists are reused for DDPM training. This U-Net model is the first-pass segmenter in the inference pipeline. Its standalone contribution under the lesion-capture protocol is the recall-matched pass1 baseline in \emph{experiment~2}.

The segmentation loss combines three terms, i.e. a strict-zero loss on normal slices, a combo loss on abnormal slices, and an adjacent-slice consistency loss, with respective weights $\lambda_{\mathrm{n}}{=}5$, $\lambda_{\mathrm{a}}{=}1$, $\lambda_{\mathrm{adj}}{=}0.1$:
\begin{equation}
\mathcal{L}_{\mathrm{seg}}
  = \lambda_{\mathrm{n}}\,\mathcal{L}_{\mathrm{strict\_zero}}(\hat{y}_{\mathrm{norm}})
    + \lambda_{\mathrm{a}}\,\mathcal{L}_{\mathrm{combo}}(\hat{y}_{\mathrm{abn}}, y_{\mathrm{abn}})
    + \lambda_{\mathrm{adj}}\,\mathcal{L}_{\mathrm{adj}}. \label{eq:lseg}
\end{equation}
The first term is the strict-zero loss and is applied on normal slices, where we want $\hat{y}\equiv 0$. Binary cross-entropy against a zero target discourages lesion activations but small prediction values could remain. We therefore add an $L_1$ magnitude term $\|\hat{y}\|_1$ (mean absolute intensity of the soft map) that pushes small positive pixels to zero:
\begin{equation}
\mathcal{L}_{\mathrm{strict\_zero}}(\hat{y})
  = \mathrm{BCE}(\hat{y},\,0) + \|\hat{y}\|_1. \label{eq:lstrict}
\end{equation}
The second term is the combo loss and is applied on abnormal slices. It is a weighted ($\alpha{=}0.6$) BCE between the prediction and the ground truth, and a weighted ($1-\alpha{=}0.4$) Tversky overlap loss~\cite{salehi2017tversky}. 
\begin{align}
\mathcal{L}_{\mathrm{combo}}(\hat{y},y)
  &= \alpha\,\mathrm{BCE}(\hat{y},y) + (1-\alpha)\,\mathcal{L}_{\mathrm{Tversky}}(\hat{y},y), \label{eq:lcombo}
\end{align}
The Tversky allows to penalize false negatives ($\beta_T{=}0.55$) slightly more than false positives ($\alpha_T{=}0.45$), which favors recall (missing lesion voxels is more costly than over-segmentation):
\begin{align}
\mathcal{L}_{\mathrm{Tversky}}(\hat{y},y)
  &= 1 - \frac{\mathrm{TP}}{\mathrm{TP}+\alpha_T\,\mathrm{FP}+\beta_T\,\mathrm{FN}}. \label{eq:ltversky}
\end{align}

The third term is an adjacent loss. Because the 2.5D stack outputs seven soft masks $\hat{y}^{(1)},\ldots,\hat{y}^{(7)}$, we also penalize abrupt changes between consecutive channels. There are six adjacent pairs $(1{,}2), (2{,}3), (3{,}4), (4{,}5), (5{,}6), (6{,}7)$, hence the sum over $k=1,\ldots,6$:
\begin{equation}
\mathcal{L}_{\mathrm{adj}}
  = \frac{1}{6}\sum_{k=1}^{6}\bigl\|\hat{y}^{(k)}-\hat{y}^{(k+1)}\bigr\|_1. \label{eq:ladj}
\end{equation}

\noindent\textbf{DDPM inpainting:} The inpainter is a MONAI 2D diffusion U-Net (single-channel $128\times128$ inputs) trained independently with Adam at a fixed learning rate $2.5\times10^{-5}$ for up to 200 epochs with batch size 40 and a DDPM noise schedule of 1000 train timesteps (standard DDPM defaults adapted to our GPU memory). Training uses normal slices only. The same patient-level train set as the segmentation is reused. Training is not stopped early by a patience rule, instead, after the 200-epoch budget, we keep the checkpoint with the lowest validation MSE between the predicted and the injected noise. At each step, a normal image $x_0$ is corrupted by a gaussian noise $\epsilon\sim\mathcal{N}(0,I)$ at a random diffusion time $t\in\{1,\ldots,1000\}$ to form the noisy sample $x_t$. The network $\epsilon_\theta$ predicts that noise and is trained with:
\begin{equation}
\mathcal{L}_{\mathrm{DDPM}} = \mathrm{MSE}\!\left(\epsilon_\theta(x_t,t),\,\epsilon\right), \label{eq:lddpm}
\end{equation}
where $\epsilon_\theta(x_t,t)$ is the predicted noise and $\epsilon$ is the injected ground-truth noise. At inference, 16$\times$16 regions repaint is applied  with a reduced schedule of 500 denoising timesteps to limit runtime.

\subsubsection{Inference}
\label{subsubsection:Inference}

\noindent\textbf{Pipeline and patch-level filter:} For each test slice, the U-Net yields a soft probability map $p_1$ binarized at a threshold $\tau_{\mathrm{pass1}}$. Suspected regions are inpainted on $16\times16$ grids using the trained DDPM, producing a normal-reconstructed image. Only pass1-positive $16\times16$ patches are reconstructed, we keep the rest of the image as it is. The same U-Net is then reapplied to that reconstruction (pass2), yielding a soft map $p_2$ used by the patch-level decision rules below. For each such patch we compute four features between the original and inpainted images (and their soft maps): $\mathrm{p95}(|p_1-p_2|)$ (95th percentile of the absolute soft-probability difference), SSIM, PSNR and RMSE.
\begin{itemize}
\item A large $\mathrm{p95}(|p_1-p_2|)$ indicates a strong inpaint effect. After inpainting, the segmenter reacts much less than on the original.
\item A small SSIM / PSNR and a large RMSE likewise also indicate a strong rewrite (appearance changed a lot).
\end{itemize}

\noindent\textbf{Decision rules:} These features are used under two independent pipeline rules (\emph{experiment~1} and \emph{experiment~2}), evaluated at two different levels (slice and voxel). 

Experiment~1 scores the entire slices (slice-wise TP/FP/FN/TN and F1). Experiment~2 scores voxel masks with two complementary metric families. Lesion Dice and lesion recall on the GT${}>0$ support only, which measure how well the lesion voxels are covered without penalizing the background false positives. The FP voxel counts and precision on all slices, which quantify the false-alarm burden outside lesions. Experiment~2 is therefore not a lesion-only regime: background FPs are reported separately from lesion Dice.

\emph{Slice screening} (\emph{experiment~1}) asks whether a slice should be flagged. Each feature is converted to a within-patient percentile rank, mapped to a TP-likeness score in [0,1], and averaged. Pass1-positive patches (containing at least 4 pixels segmented above $\tau_{\mathrm{pass1}}=0.2$) are kept if that TP-likeness score exceeds a frozen threshold of 0.157. Low-scoring patches are dropped as likely false alarms. A slice is flagged positive if and only if at least one of its pass1-positive patches survives this filter, otherwise it is counted as negative. Here $\tau_{\mathrm{pass1}}=0.2$ is the U-Net operating threshold from the best-Dice epoch of the trained segmenter. The score threshold and the minimal pixel count are chosen with the validation set (FN-budget selection on the shared rule) under a FN budget of 2, then locked for test. Typical cases: (i)~true lesion with strong appearance change and/or large $|p_1-p_2|$ giving a high score: slice remains positive (not filtered), (ii)~false positive with little change giving a low score: all patches dropped, slice becomes negative and is filtered, (iii)~ambiguous voxels or imperfect inpaint giving a score near the threshold: predicted positive slice filtered or not, depending on the trade-off between FP reduction and recall.

\emph{Lesion-volume cleaning} (\emph{experiment~2}) produces the cleaned pass1 voxel mask. Start from the pass1 binary mask at a very permissive $\tau_{\mathrm{pass1}}=0.01$. Among pass1-positive patches, those with $\mathrm{p95}(|p_1-p_2|)\geq0.85$ (strong soft-map change after inpainting) receive an extra pass2 check: a pass1-positive voxel is retained only if $p_2>\tau_{\mathrm{clean}}=0.15$, otherwise it is removed. In patches with $\mathrm{p95}(|p_1-p_2|)<0.85$, no pass2 check is applied and pass1 is left unchanged. Thus, the cleaned mask is always a subset of pass1. The $\mathrm{p95}$ gate and $\tau_{\mathrm{clean}}$ were chosen under a $\geq95\,\%$ lesion-recall floor relative to pass1 at $\tau_{\mathrm{pass1}}=0.01$. For a fair comparison we also report a recall-matched pass1 baseline (segmenter alone: single $\tau_{\mathrm{pass1}}{\approx}0.035$ tuned on validation so lesion recall matches the cleaned pipeline). Typical cases are: (i)~TP strongly rewritten with high $\mathrm{p95}(|p_1-p_2|)$ and low and $p_2$. It implies that TP may be removed (recall cost). (ii)~FP strongly rewritten with high $\mathrm{p95}$ and low and $p_2$. It implies FP removal (desired). (iii)~TP weakly rewritten with little change (low $\mathrm{p95}$) and $p_2$ high. We do not go through pass2 and keep the TP (desired). (iv)~FP weakly rewritten with low $\mathrm{p95}$. No pass2 and FP remains. The interest is empirical: under the recall floor, case (ii) cuts FP burden while limiting case (i). The pipeline also returns the synthetic normal-reconstructed image for review.

\section{Results}
\label{sec:results}

\subsection{Slice-level screening (experiment~1)}
\label{sec:results_slice}

Experiment~1 asks whether the inpaint-guided signal filter can reduce false-alarm slices without collapsing lesion recall. On the 8 validation patients we froze the screening rule under an FN-budget of~2 (combo rank-mean, minimum pixels count of 4, score threshold $\approx0.157$), while pass1 remained binarized at the segmenter operating point $\tau_{\mathrm{pass1}}=0.2$. Under that locked rule, the best pooled results from these parameters are described in table~\ref{tab:slice_screening_val}. 
\begin{table}[htbp]
\centering
\caption{Validation ($n{=}8$): slice screening (experiment~1) before and after filtering}
\label{tab:slice_screening_val}
\begin{tabular*}{\columnwidth}{@{\extracolsep{\fill}}lcc@{}}
\toprule
\textbf{Metric} & \textbf{Pass1 only} & \textbf{After filtering} \\
\midrule
TP/FP/FN/TN & 556/904/19/962 & 551/791/24/1075 \\
Precision & 0.381 & 0.411 \\
Recall & 0.967 & 0.958 \\
F1 & 0.546 & 0.575 \\
Specificity & 0.516 & 0.576 \\
Balanced accuracy & 0.741 & 0.767 \\
\bottomrule
\end{tabular*}
\end{table}
FP slices fall from 904 to 791 ($-12.5\,\%$ of baseline FP) while recall is reduced though stays high (from 0.967 to 0.958) and F1 rises from 0.546 to 0.575. The same frozen rule transferred to the 13 test patients and results are reported in table~\ref{tab:slice_screening}. 
\begin{table}[!h]
\centering
\caption{Test ($n{=}13$): slice screening (experiment~1) before and after filtering}
\label{tab:slice_screening}
\begin{tabular*}{\columnwidth}{@{\extracolsep{\fill}}lcc@{}}
\toprule
\textbf{Metric} & \textbf{Pass1 only} & \textbf{After filtering} \\
\midrule
TP/FP/FN/TN & 874/1361/89/2025 & 838/1134/125/2252 \\
Precision & 0.391 & 0.425 \\
Recall & 0.908 & 0.870 \\
F1 & 0.547 & 0.571 \\
Specificity & 0.598 & 0.665 \\
Balanced accuracy & 0.753 & 0.768 \\
\bottomrule
\end{tabular*}
\end{table}
Filtering raised F1 from 0.547 to 0.571 and cut FP slices by $16.7\,\%$ (from 1361 to 1134), with a modest recall cost (from 0.908 to 0.870). Precision, specificity and balanced accuracy moved in the same direction. Overall, screening behaves as a conservative false-alarm cleaner on full stacks rather than as a lesion-Dice optimizer.

\subsection{Voxel-level lesion-volume cleaning (experiment~2)}
\label{sec:results_frozen}

Experiment~2 addresses the clinical mask question: does inpaint-guided cleaning improve lesion overlap while reducing background false positives relative to a very sensitive pass1 and to a single carefully chosen pass1 threshold at matched lesion recall? Let $\hat{y}_{\mathrm{cleaned}}$ be pass1 after signal cleaning. We report the lesion Dice on the GT${}>0$ signal ($2\,\mathrm{TP}/(2\,\mathrm{TP}+\mathrm{FN})$), which tracks lesion coverage. Lesion recall uses the same GT${}>0$ domain. Separately, FP voxel counts and precision are computed on all slices, including the background. High lesion Dice under permissive $\tau_{\mathrm{pass1}}=0.01$ is therefore expected: it mainly reflects high lesion recall, not low false alarms. On validation (Table~\ref{tab:frozen_val}), settings chosen under a 95\% lesion-recall floor reduced FP voxels by $51\,\%$ (from 383\,000 to 189\,000) while lesion recall moved from 0.935 to 0.900 and lesion Dice from 0.967 to 0.948. 
\begin{table}[!h]
\centering
\caption{Validation ($n=8$), lesion-volume cleaning (experiment~2): pass1@0.01 vs pass1 cleaned. Lesion Dice $=2\mathrm{TP}/(2\mathrm{TP}+\mathrm{FN})$ and recall on GT$>$0. FP voxels and precision on all slices}
\label{tab:frozen_val}
\begin{tabular*}{\columnwidth}{@{\extracolsep{\fill}}lcccc@{}}
\toprule
\textbf{Method} & \textbf{Lesion Dice} & \textbf{FP (voxels)} & \textbf{Recall} & \textbf{Precision} \\
\midrule
Pass1 @ 0.01 & 0.967 & 383\,000 & 0.935 & 0.099 \\
Pass1 cleaned (full pipeline) & 0.948 & 189\,000 & 0.900 & 0.176 \\
\bottomrule
\end{tabular*}
\end{table}
On the test set (Table~\ref{tab:frozen_test}), the same rule cut FP voxels by $62\,\%$ (from 704\,000 to 269\,000), with lesion recall slightly reduced from 0.868 to 0.817 and lesion Dice from 0.930 to 0.899. 
\begin{table}[!h]
\centering
\caption{Test ($n=13$), lesion-volume cleaning (experiment~2): pass1 vs pass1 cleaned vs recall-matched pass1. Lesion Dice $=2\mathrm{TP}/(2\mathrm{TP}+\mathrm{FN})$ and recall on GT$>$0. FP voxels and precision on all slices}
\label{tab:frozen_test}
\begin{tabular*}{\columnwidth}{@{\extracolsep{\fill}}lcccc@{}}
\toprule
\textbf{Method} & \textbf{Lesion Dice} & \textbf{FP (voxels)} & \textbf{Recall} & \textbf{Precision} \\
\midrule
Pass1 @ 0.01 & 0.930 & 704\,000 & 0.868 & 0.060 \\
Pass1 cleaned (full pipeline) & 0.899 & 269\,000 & 0.817 & 0.136 \\
Pass1 @ $\tau{\approx}0.035$ (recall matched) & 0.895 & 195\,000 & 0.810 & 0.177 \\
\bottomrule
\end{tabular*}
\end{table}
At matched lesion recall ($\sim$81\%), however, a single pass1 threshold ($\tau{\approx}0.035$) still produced fewer FP voxels than the cleaned pipeline ($195\,000$ vs $269\,000$) with similar lesion Dice ($0.895$ vs $0.899$). Cleaning therefore helps against an overly sensitive pass1 on the FP-count axis, but does not outperform careful thresholding when lesion coverage (lesion Dice / recall) is held fixed. Screening gains (experiment~1) and the normal-reconstructed image remain the complementary arguments for utility.

\subsection{Qualitative examples}
\label{sec:results_qual}

\begin{figure}[!h]
\centering
\includegraphics[width=\textwidth]{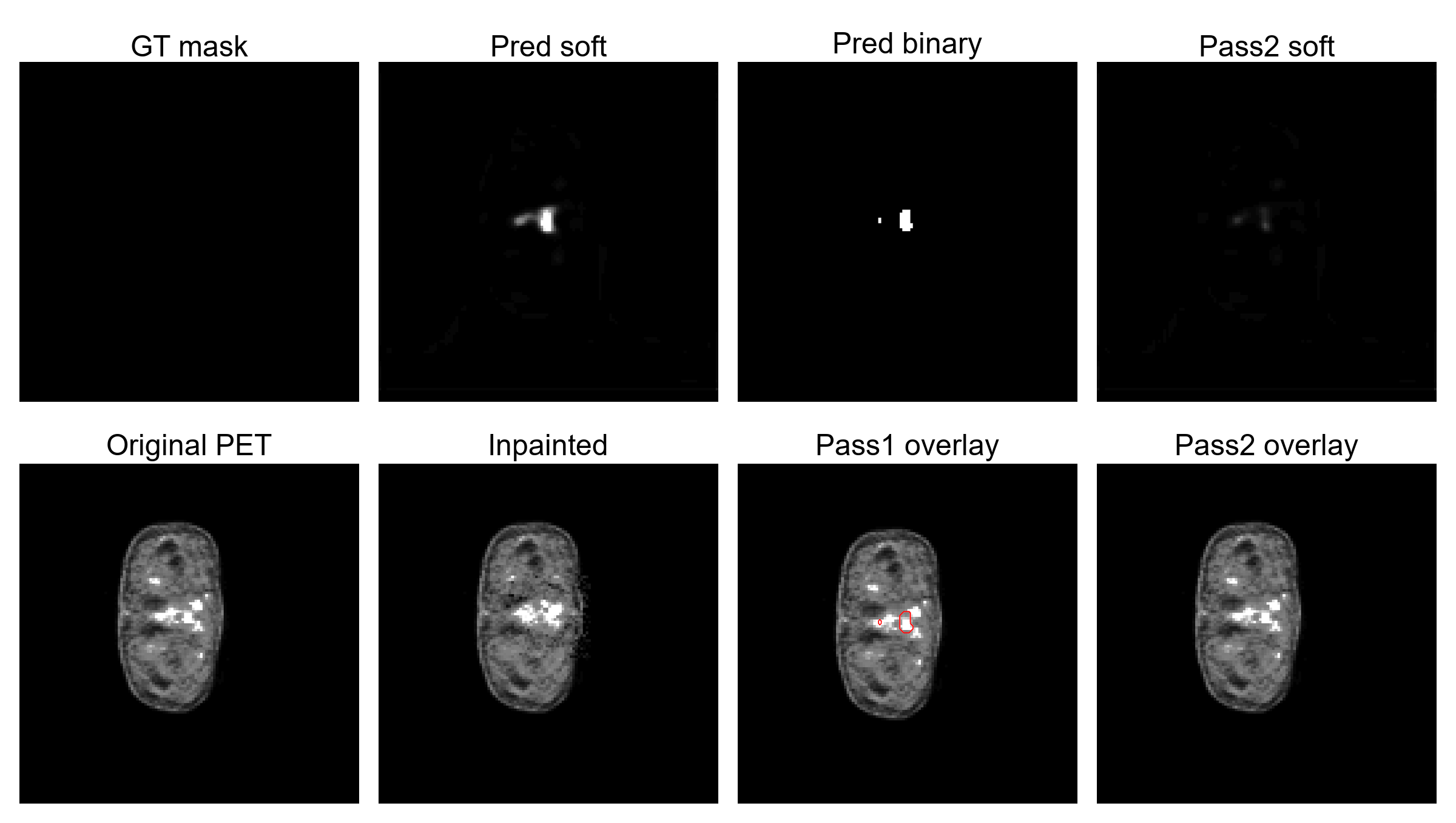}
\caption{Success example showing pass1 false-positive areas fully cleared after inpainting. From left to right, top to bottom, the image is composed of the ground-truth mask, the predicted soft map, the predicted binary mask and the pass2 soft map on the inpainted image, the original PET slice, the inpainted normal reconstruction, the pass1 overlay (PET with pass1 in red and GT in green) and the pass2 overlay (PET with pass2 in red and GT in green)}
\label{fig:qual_success_fp}
\end{figure}

\begin{figure}[H]
\centering
\includegraphics[width=\textwidth]{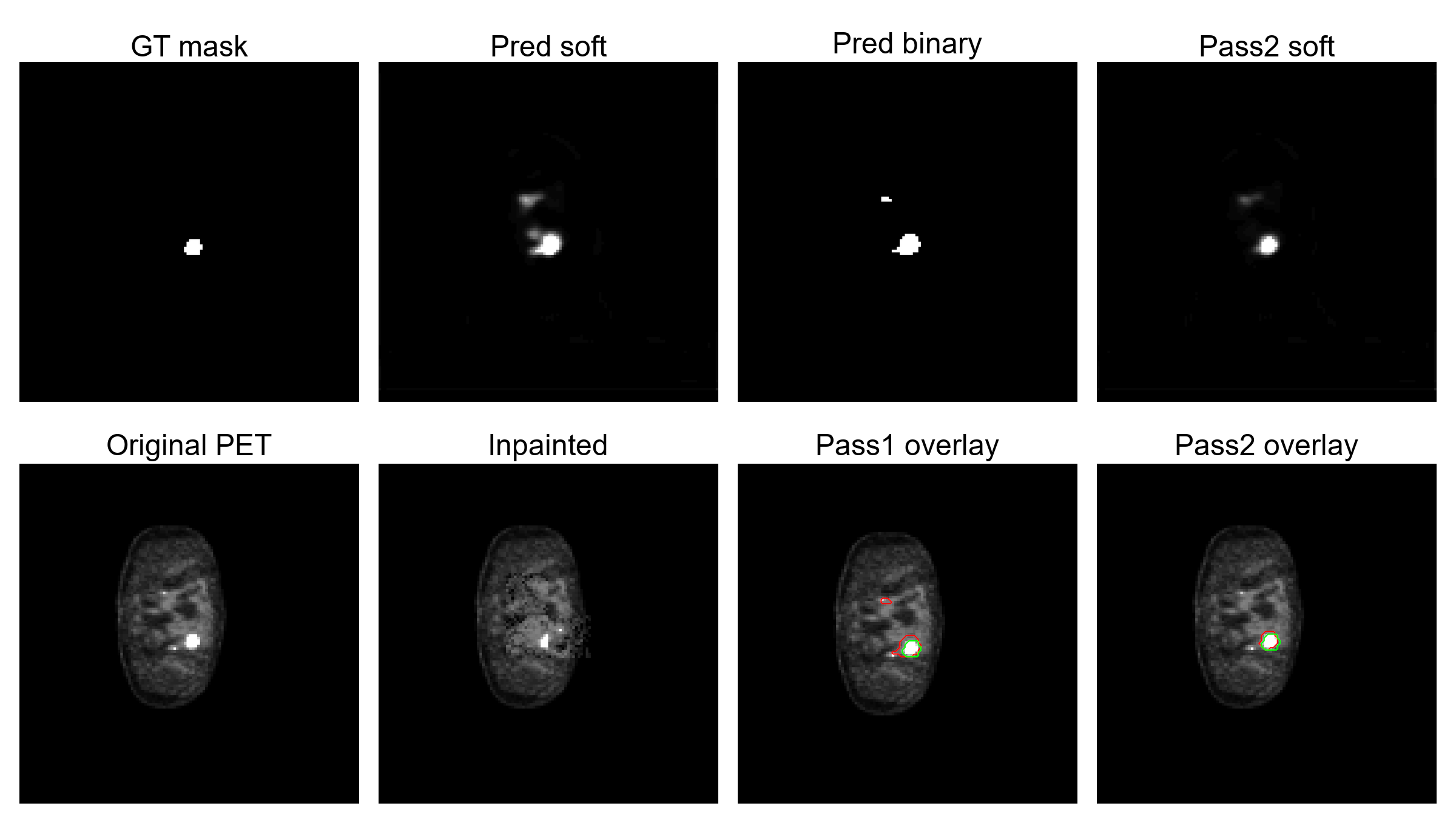}
\caption{Mitigated success example showing pass1 false-positive cleaning after inpainting, though true-positive remaining. From left to right, top to bottom, the image is composed of the ground-truth mask, the predicted soft map, the predicted binary mask and the pass2 soft map on the inpainted image, the original PET slice, the inpainted normal reconstruction, the pass1 overlay (PET with pass1 in red and GT in green) and the pass2 overlay (PET with pass2 in red and GT in green)}
\label{fig:qual_success}
\end{figure}

\begin{figure}[!h]
\centering
\includegraphics[width=\textwidth]{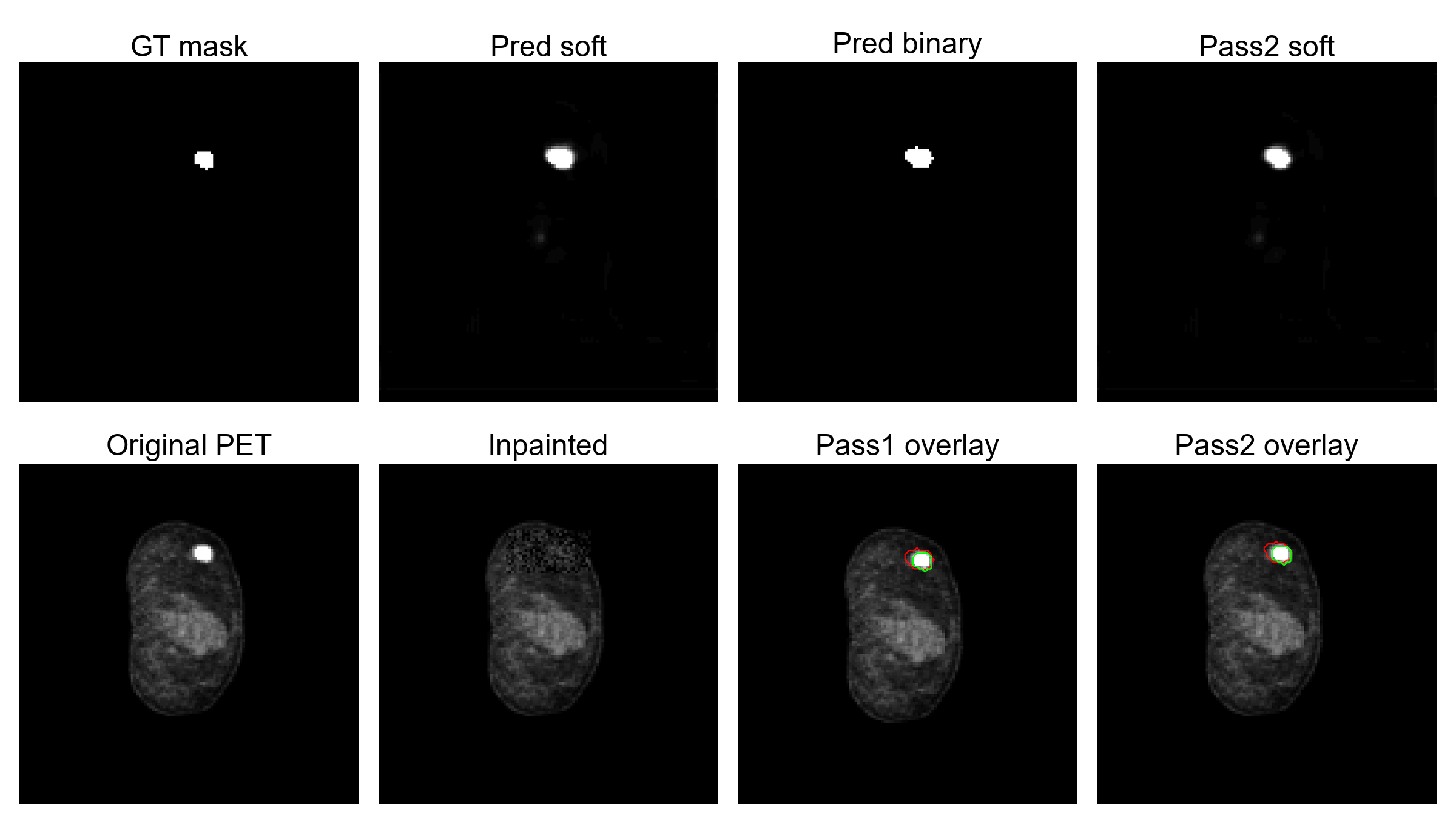}
\caption{Mitigated success example showing successful inpainting but pass2 soft map positive. From left to right, top to bottom, the image is composed of the ground-truth mask, the predicted soft map, the predicted binary mask and the pass2 soft map on the inpainted image, the original PET slice, the inpainted normal reconstruction, the pass1 overlay (PET with pass1 in red and GT in green) and the pass2 overlay (PET with pass2 in red and GT in green)}
\label{fig:qual_failure_pass2}
\end{figure}

\begin{figure}[H]
\centering
\includegraphics[width=\textwidth]{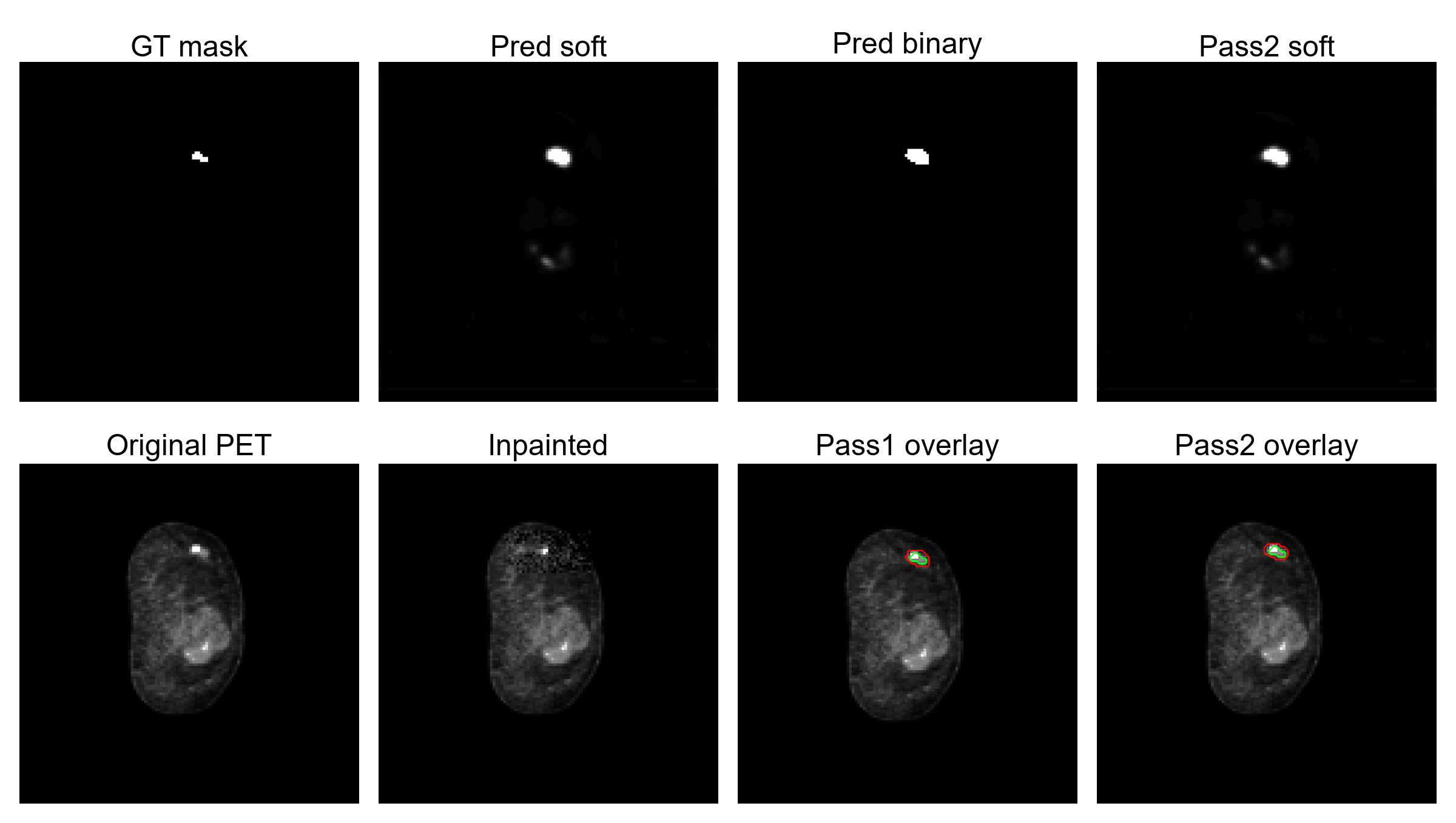}
\caption{Failure example showing that inpainting fails to erase pathological uptake yielding to pass2 soft map unchanged. From left to right, top to bottom, the image is composed of the ground-truth mask, the predicted soft map, the predicted binary mask and the pass2 soft map on the inpainted image, the original PET slice, the inpainted normal reconstruction, the pass1 overlay (PET with pass1 in red and GT in green) and the pass2 overlay (PET with pass2 in red and GT in green)}
\label{fig:qual_failure_inpaint}
\end{figure}

Figures~\ref{fig:qual_success_fp} to~\ref{fig:qual_failure_inpaint} illustrate the inference pipeline on independent test slices, before any decision rules, at $\tau{=}0.2$ for both passes. From left to right, the top row shows the ground-truth mask, the pass1 predicted soft map, the pass1 predicted binary mask and the pass2 soft map on the inpainted image. The bottom row shows the original PET slice, the inpainted normal reconstruction, the pass1 overlay (PET with pass1 in red and GT in green) and the pass2 overlay (PET with pass2 in red and GT in green). These views expose pass1 evidence, the normal reconstruction, and the pass1 to pass2 change. Residual signal on the pass2 soft map means $|p_1-p_2|$ stays modest. A pass1 clearing means the rewrite convinced the segmenter.

Figure~\ref{fig:qual_success_fp} is a successful false-positive cleaning on a GT-negative slice.
The ground truth mask is empty, yet the pass1 segmentation marks a central focus being a false positive. After inpainting, the pass2 soft map is empty, erasing this area. That complete pass1-pass2 drop is exactly the FP-like signal that experiment~1 is designed to exploit through $\mathrm{p95}(|p_1-p_2|)$ and appearance scores, without any competing true-positive support to protect.

Figure~\ref{fig:qual_success}, as for it, shows a mixed case: a false positive is cleaned, but a true-positive area is only partly rewritten.
The pass1 segmenter marks two different areas whereas the ground truth spots only one. After inpainting, the pass2 soft segmentation retains the true-positive area and drops that second false-positive area. This pass1-pass2 drop is again the FP-like signal used in experiment~1, while the kept true-positive signal reminds that experiment~2 must protect recall when true lesions are rewritten. In the inpainted sub-image the true-positive area is slightly softened but not enough to disappear in pass2.

Figure~\ref{fig:qual_failure_pass2} brings an example where appearance change does not systematically imply a segmentation change.
The inpainted sub-image looks successfully rewritten, yet the pass2 soft map remains strongly positive on the ground-truth (true-positive) area. SSIM, PSNR and RMSE may then look favourable while $|p_1-p_2|$ stays modest, so experiment~1 scores the signal as FP-like and the pass2 gate for experiment~2 is weakly informative. Here, the convincing normal reconstruction does not automatically yield a reliable keep/drop signal.

Figure~\ref{fig:qual_failure_inpaint} is an example where neither the inpainter managed to reconstruct correctly the slice nor the pass2 generated well the normal estimated segmentation. 
The inpainted panel still shows the bright uptake (even if slightly erased), the pass2 soft map stays positive, and the normal reconstruction is not clinically usable. Without an effective rewrite, neither appearance scores nor $|p_1-p_2|$ can drive filtering. 

Overall, the qualitative examples show different levels of success and failure, all informative for a practitioner inspection, while the decision rules remain a separate, quantitatively validated stage.

\section{Discussion}
\label{sec:discussion}
This work proposes a dual-output assistant for practitioner-in-the-loop review rather than a state-of-the-art lesion detector. Classical U-Net pipelines already achieve strong lesion coverage in PET, yet they still flood the reader with physiological false alarms and offer little explanation of why a signal was called positive. By reconstructing a synthetic normal image of pass1-suspicious patches and re-scoring it with the same network, we obtain both a cleaned decision path and an image that a practitioner can compare with the original PET.

Experiment~1 shows that the pipeline is useful for slice screening. False-positive slices fell by $16.7\,\%$ on the test patients, while screening F1 rose slightly. Recall decreased only modestly, and precision, specificity and balanced accuracy moved in the same favourable direction (Table~\ref{tab:slice_screening}). The same patterns were already visible on the validation patients used to lock the parameters
(Table~\ref{tab:slice_screening_val}). Taken together, these numbers support a clear operational reading: the filter behaves as a false-alarm cleaner. It does not outperform existing lesion detectors, but it removes a non-negligible fraction of false alarms while preserving most true-positive slices.

Experiment~2 pushes the same conclusions one level deeper, from slice flags to voxel masks. Starting from a deliberately permissive pass1 ($\tau{=}0.01$), inpaint-guided cleaning reduced FP voxels by $51\,\%$ and $62\,\%$ on the validation and test sets respectively, while lesion recall on GT${}>0$ voxels remained high and lesion Dice moved only from 0.930 to 0.899 (Tables~\ref{tab:frozen_val} and~\ref{tab:frozen_test}).
Note that in our protocol, lesion Dice is computed on GT${}>0$ voxels and therefore measures coverage, not purity. Background false positives are counted separately and also drive the precision metric towards a poor value.

The negative result is equally important. When lesion recall is matched at about $81\,\%$, a single pass1 threshold near $\tau{\approx}0.035$ still yields fewer FP voxels than the pipeline, with essentially identical lesion Dice (Table~\ref{tab:frozen_test}). In other words, generative rewriting and signal filtering help against a sensitive operating point, but do not outperform careful thresholding of the segmenter alone. This result is part of the contribution: it prevents overselling inpainting as a substitute for threshold selection, and it
clarifies where the method still adds value beyond voxel Dice, namely slice-level screening and the normal-reconstructed image.

The qualitative figures (Figures~\ref{fig:qual_success_fp} to~\ref{fig:qual_failure_inpaint}) make these trade-offs concrete. A pass1 false alarm can disappear completely after inpainting (Fig.~\ref{fig:qual_success_fp}). Cleaning can also remove a false alarm while the true lesion remains positive on pass2 (Fig.~\ref{fig:qual_success}). This is useful for Experiment~1, but a reminder that Experiment~2 must still protect recall. The pipeline can fail in two ways. Either pass2 stays positive despite a convincing rewrite, so that appearance scores and $|p_1-p_2|$ disagree (Fig.~\ref{fig:qual_failure_pass2}), or inpainting itself fails to remove the positive signal, in which case neither the normal reconstruction nor the pass1-to-pass2 drop is informative (Fig.~\ref{fig:qual_failure_inpaint}).

Beyond these metrics, the dual output provides a valuable paired view: displaying the cleaned lesion mask alongside its synthetic normal counterpart gives the reader an intuitive "before/after" reference, making visible where the acquired image deviates from a plausible normal appearance. Formal reader studies, in which clinicians compare standard and dual-output reads, are needed to quantify this clinical impact.

Several limitations remain. The test set contains only thirteen patients, so the reported values should be read as a descriptive protocol rather than as robust statistics. We evaluate 2D axial slices rather than whole-body 3D volumes, and disease presentation varies widely across subjects. This heterogeneity makes the task harder on such a small dataset, but it is also a favourable point for external validity, since the method is not tuned to a single, homogeneous disease pattern.

A further limitation is the generative backbone itself. Unlike the segmenter encoder (ImageNet-pretrained), the MONAI diffusion U-Net was trained from scratch on PET and saw disease-free slices only, with no medical pretrained weights. Its capacity (channel widths, attention levels, residual depth) was reduced to fit GPU memory. Its architecture, noise schedule and pretraining could therefore be challenged, as could alternatives such as GANs, transformer-based generators or faster diffusion samplers. Three practical issues matter for clinical deployment. First, inference remains slow even after reducing the 1000 training timesteps to 500 RePaint steps: inference takes about 40\,min to 2.5\,h depending on the reconstruction areas, i.e.\ roughly 13\,s per patch when batched to fill our 48\,GB GPU. This cost is structural, since each patch requires hundreds of sequential denoising steps and RePaint further resamples at each step to keep the known context consistent. Second, visual quality is unstable across patches: some reconstructions are highly realistic, while others show artificial textures or residual lesion-like blobs. This reflects stochastic sampling, imperfect mask support and disease-free-only training without lesion-aware priors. Fewer inference steps also trade fidelity for speed. Third, useful throughput requires substantial GPU memory: even with mixed precision, our 48\,GB device stabilized at about 225 parallel patches, hardware that is not reasonably available in clinical settings. These points are deployment limitations and avenues for future comparison.

Future work will extend this framework to 3D organ-level volumes and multi-angle MIP reconstructions, building on recent work combining MIPs with deep learning for PET/CT lesion segmentation~\cite{Constantino795}, to further enhance practitioner-in-the-loop review.

\section{Conclusions}
\label{sec:conclusions}

Three messages should remain from this work. First, inpaint-guided filtering reduces false-alarm slices and background FP voxels relative to a very sensitive pass1, at an acceptable coverage cost. Second, at matched lesion recall, the pipeline does not outperform a carefully chosen single pass1 threshold, so thresholding remains a strong baseline for mask purity. Third, the method contribution is the dual output itself: a cleaned decision path together with a synthetic normal reconstructed image whose pass1/pass2 behaviour is visually and quantitatively linked to the filtering rules. That is the regime in which the pipeline is most honestly useful, as an assistant for review, not as a pure replacement for a segmentation task.

\section*{Acknowledgments}
We thank the AutoPET organizers for making the data publicly available.

\section*{Declarations}

\textbf{Conflict of interest:} The authors have no relevant financial or non-financial interests to disclose.

\textbf{Funding:} The authors declare that no funds, grants, or other support were received during the preparation of this manuscript.

\textbf{Ethics approval:} Ethical approval was not required because this study involved secondary analysis of publicly available, deidentified data from the AutoPET IV / FDG-PET-CT-Lesions collection of The Cancer Imaging Archive.

\textbf{Consent to participate:} Not applicable.

\textbf{Consent for publication:} Not applicable.

\textbf{Data availability:} The AutoPET / FDG-PET-CT-Lesions data~\cite{AUTOPET} are available from The Cancer Imaging Archive at https://doi.org/10.7937/gkr0-xv29, subject to its terms of use. Analysis code and frozen evaluation outputs are available from the corresponding author on reasonable request.

\textbf{Author contributions:} Arnaud Bougaham contributed to the study design and methodology development, performed data preprocessing, software implementation, hyperparameter tuning, and model training and testing, conducted the analyses, and contributed to manuscript preparation, revision, review, and editing. Florentin Kucharczak conceived the study, contributed to the study design, methodology development, and selection of the modeling approaches, guided the experimental and analysis strategy, supervised and administered the project, provided clinical guidance, interpreted the results, and contributed to manuscript preparation, critical revision, review, and editing. Maxence Bomo contributed to the methodology, and performed the first draft experimentation. Tom Paunet and Denis Mariano-Goulart administered the project, reviewed and approved the final manuscript.

\bibliography{sn-bibliography}

@article{AUTOPET,
  author={Gatidis, S. and Kuestner, T.},
  title={A whole-body FDG-PET/CT dataset with manually annotated tumor lesions 
(FDG-PET-CT-Lesions)},
  journal={The Cancer Imaging Archive},
  number={Dataset},
  year={2022},
  doi={10.7937/gkr0-xv29}
}

@article{Constantino795,
  author    = {Constantino, Cl{\'a}udia S. and Oliveira, Francisco P.M. and Machado, Marisa and Vinga, Susana and Costa, Durval C.},
  title     = {The Use of Maximum-Intensity Projections and Deep Learning Adds Value to the Fully Automatic Segmentation of Lesions Avid for [{18F}]FDG and [{68Ga}]Ga-PSMA in PET/CT},
  journal   = {Journal of Nuclear Medicine},
  volume    = {66},
  number    = {5},
  pages     = {795--801},
  year      = {2025},
  doi       = {10.2967/jnumed.124.269067},
  publisher = {Society of Nuclear Medicine},
  issn      = {0161-5505},
  url       = {https://jnm.snmjournals.org/content/66/5/795}
}

@article{Bai2024_BMC,
  author={Bai, A. and Si, M. and Xue, P. and Qu, Y. and Jiang, Y.},
  title={Artificial intelligence performance in detecting lymphoma from medical imaging: a systematic review and meta-analysis},
  journal={BMC Med Inform Decis Mak},
  volume={24},
  number={1},
  pages={13},
  year={2024}
}

@article{BlancDurand2021_EJNMMI,
  author={Blanc-Durand, P. and Jégou, S. and Kanoun, S. and Berriolo-Riedinger, A. and Bodet-Milin, C. and Kraeber-Bodéré, F. and Carlier, T. and Le Gouill, S. and Casasnovas, R.-O. and Meignan, M. and Itti, E.},
  title={Fully automatic segmentation of diffuse large B cell lymphoma lesions on 3D FDG-PET/CT for total metabolic tumour volume prediction using a convolutional neural network},
  journal={Eur J Nucl Med Mol Imaging},
  year={2021},
  volume={48},
  pages={1362--1370}
}

@article{Boellaard2024_JNM,
  author={Boellaard, R. and Buvat, I. and Nioche, C. and Ceriani, L. and Cottereau, A.-S. and Guerra, L. and Hicks, R. J. and Kanoun, S. and Kobe, C. and Loft, A. and Schöder, H. and Versari, A. and Voltin, C.-A. and others},
  title={International Benchmark for Total Metabolic Tumor Volume Measurement in Baseline (18)F-FDG PET/CT of Lymphoma Patients: A Milestone Toward Clinical Implementation},
  journal={J Nucl Med},
  volume={65},
  number={9},
  pages={1343--1348},
  year={2024}
}

@article{Constantino2023_JDigitImaging,
  author={Constantino, C. S. and Leocádio, S. and Oliveira, F. P. M. and Silva, M. and Oliveira, C. and Castanheira, J. C. and others},
  title={Evaluation of semiautomatic and deep learning-based fully automatic segmentation methods on [(18)F]FDG PET/CT images from patients with lymphoma},
  journal={J Digit Imaging},
  volume={36},
  pages={1864--1876},
  year={2023}
}

@article{Jiang2022_EurRadiol,
  author={Jiang, C. and Chen, K. and Teng, Y. and Ding, C. and Zhou, Z. and Gao, Y. and Wu, J. and He, J. and He, K. and Zhang, J.},
  title={Deep learning-based tumour segmentation and total metabolic tumour volume prediction in the prognosis of diffuse large B-cell lymphoma patients in 3D FDG-PET images},
  journal={Eur Radiol},
  volume={32},
  pages={4801--4812},
  year={2022}
}

@article{Zhou2021_AJNMMI,
  author={Zhou, Z. and Jain, P. and Lu, Y. and Macapinlac, H. and Wang, M. L. and Son, J. B. and Pagel, M. D. and Xu, G. and Ma, J.},
  title={Computer-aided detection of mantle cell lymphoma on (18)F-FDG PET/CT using a deep learning convolutional neural network},
  journal={Am J Nucl Med Mol Imaging},
  volume={11},
  number={4},
  pages={260--270},
  year={2021}
}

@article{Huang2025_MedPhys,
  author={Huang, H. and Qiu, L. and Yang, S. and Li, L. and Nan, J. and Li, Y. and Han, C. and Zhu, F. and Zhao, C. and Zhou, W.},
  title={3D lymphoma segmentation on PET/CT images via multi-scale information fusion with cross-attention},
  journal={Med Phys},
  volume={52},
  number={6},
  pages={4371--4389},
  year={2025}
}

@article{Shi2023_JBHI,
  author={Shi, T. and Jiang, H. and Wang, M. and Diao, Z. and Zhang, G. and Yao, Y.-D.},
  title={Metabolic Anomaly Appearance Aware U-Net for Automatic Lymphoma Segmentation in Whole-Body PET/CT Scans},
  journal={IEEE J Biomed Health Inform},
  volume={27},
  number={5},
  pages={2465--2476},
  year={2023}
}

@article{Tarai2025_Heliyon,
  author={Tarai, S. and Lundström, E. and Ahmad, N. and Strand, R. and Ahlström, H. and Kullberg, J.},
  title={Whole-body tumor segmentation from FDG-PET/CT: Leveraging a segmentation prior from tissue-wise projections},
  journal={Heliyon},
  volume={11},
  pages={e41038},
  year={2025}
}

@article{Xue2023_PhysMedBiol,
  author={Xue, H. and Fang, Q. and Yao, Y. and Teng, Y.},
  title={3D PET/CT tumor segmentation based on nnU-Net with GCN refinement},
  journal={Phys Med Biol},
  volume={68},
  number={18},
  year={2023}
}

@article{Zotova2025_CMPB,
  author={Zotova, D. and Pinon, N. and Trombetta, R. and Bouet, R. and Jung, J. and Lartizien, C.},
  title={GAN-based synthetic FDG PET images from T1 brain MRI can serve to improve performance of deep unsupervised anomaly detection models},
  journal={Comput Methods Programs Biomed},
  volume={265},
  pages={108727},
  year={2025}
}

@article{Lei2019_PhysMedBiol,
  author={Lei, Y. and Dong, X. and Wang, T. and Higgins, K. and Liu, T. and Curran, W. J. and Mao, H. and Nye, J. A. and Yang, X.},
  title={Whole-body PET estimation from low count statistics using cycle-consistent generative adversarial networks},
  journal={Phys Med Biol},
  volume={64},
  number={21},
  pages={215017},
  year={2019}
}

@article{Ghafari2022_PhysMedBiol,
  author={Ghafari, A. and Sheikhzadeh, P. and Seyyedi, N. and Abbasi, M. and Farzenefar, S. and Yousefirizi, F. and Ay, M. R. and Rahmim, A.},
  title={Generation of (18)F-FDG PET standard scan images from short scans using cycle-consistent generative adversarial network},
  journal={Phys Med Biol},
  volume={67},
  number={21},
  year={2022}
}

@inproceedings{salehi2017tversky,
  title={Tversky loss function for image segmentation using 3D fully convolutional deep networks},
  author={Salehi, Seyed Sadegh Mohseni and Erdogmus, Deniz and Gholipour, Ali},
  booktitle={International workshop on machine learning in medical imaging},
  pages={379--387},
  year={2017},
  organization={Springer}
}

@article{ho2020denoising,
  title={Denoising diffusion probabilistic models},
  author={Ho, Jonathan and Jain, Ajay and Abbeel, Pieter},
  journal={Advances in neural information processing systems},
  volume={33},
  pages={6840--6851},
  year={2020}
}

@inproceedings{lugmayr2022repaint,
  title={Repaint: Inpainting using denoising diffusion probabilistic models},
  author={Lugmayr, Andreas and Danelljan, Martin and Romero, Andres and Yu, Fisher and Timofte, Radu and Van Gool, Luc},
  booktitle={2022 IEEE/CVF conference on computer vision and pattern recognition (CVPR)},
  pages={11451--11461},
  year={2022},
  organization={IEEE}
}

\end{document}